\documentclass{article} 
\usepackage{iclr2027_conference,times}

\usepackage{amsmath,amsfonts,bm}

\def\eqref#1{equation~\ref{#1}}

\def\1{\bm{1}}

\DeclareMathAlphabet{\mathsfit}{\encodingdefault}{\sfdefault}{m}{sl}
\SetMathAlphabet{\mathsfit}{bold}{\encodingdefault}{\sfdefault}{bx}{n}

\usepackage{hyperref}
\usepackage{url}
\usepackage{booktabs}   
\usepackage{multirow}   
\usepackage{graphicx}   
\usepackage{placeins}   
\usepackage{amssymb}
\usepackage[most]{tcolorbox}

\newcommand{\maintablespacing}{%
  \setlength{\belowcaptionskip}{6pt}%
  \renewcommand{\arraystretch}{1.12}%
}

\definecolor{prompttitle}{HTML}{4B4A7F}
\definecolor{promptbody}{HTML}{F7F7FC}
\newtcolorbox{promptbox}[1]{
  enhanced,
  unbreakable, 
  colback=promptbody,
  colframe=prompttitle,
  colbacktitle=prompttitle,
  coltitle=white,
  fonttitle=\bfseries,
  title={#1},
  boxrule=0.7pt,
  arc=2pt,
  left=2.5mm,
  right=2.5mm,
  top=1.5mm,
  bottom=1.5mm,
  before skip=6pt,
  after skip=8pt
}

\title{Phy-Judger: Learned Physics Rewards for Joint Prompt and Video RL}

\author{%
  \begin{minipage}[t]{\dimexpr\textwidth-2\tabcolsep\relax}
    \centering\normalfont
    \textbf{Hui Li}\textsuperscript{1\,2}\quad
    \textbf{Jun Dan}\textsuperscript{2}\quad
    \textbf{Chaojie Mao}\textsuperscript{2}\quad
    \textbf{Yiyi Liao}\textsuperscript{3}\quad
    \textbf{Yu Liu}\textsuperscript{2}\quad
    \textbf{Siyu Zhu}\textsuperscript{1}\\[3pt]
    \small
    \textsuperscript{1}\,Fudan University\quad
    \textsuperscript{2}\,Token Foundry, Alibaba\quad
    \textsuperscript{3}\,Zhejiang University\\[3pt]
    {\hypersetup{hidelinks}%
     \href{https://crystallee-ai.github.io/Phy-judger-pages/}{\textcolor{blue!60!black}{\textbf{Project Page}}}}
  \end{minipage}%
}

\iclrfinalcopy 
\begin{document}

\maketitle
\ificlrfinal
  \lhead{Preprint}
  \begingroup
    \renewcommand{\thefootnote}{}
    \footnotetext[0]{Hui Li is an intern at Token Foundry, Alibaba.}
  \endgroup
\fi

\begin{abstract}
While modern video generators synthesize visually compelling clips, they frequently violate basic physical laws. 
Many reinforcement learning (RL) methods for video generation rely on hand-crafted verifiers that use object tracks, 3D estimates, or simulation states to check individual physical properties.
These measurements can be unreliable in open-world scenes, and violations outside each verifier's scope go unpenalized.
We learn a reward that localizes physical violations in space and time and use it to jointly train a prompt rewriter and a video generator through online RL.
We curate 10,114 video preference pairs spanning 25 sub-scenes in five physical categories.
We assign preferences by construction, pairing real and synthetic videos, outputs of stronger and weaker generators, or videos generated from original and perturbed prompts.
Annotators identify the visible evidence for each label, and we filter the resulting rationales for consistency.
We train \textbf{Phy-Judger}, a vision-language reward model, to identify violations with time intervals and bounding boxes before predicting preferences and scores across six physical dimensions.
Both policies learn from the same generated videos using advantages normalized separately for each dimension.
When prompts omit physical details, the rewriter specifies material, contact, and support conditions while preserving the requested event.
Joint RL raises VBench-2.0 Physics from 75.80\% to 78.83\% on MiniMax-H3 and from 59.76\% to 64.14\% on Wan2.1-1.3B.
On MiniMax-H3, it also raises PhyWorldBench physical commonsense from 0.155 to 0.203 and yields a 16.0-percentage-point win--loss margin in blinded human evaluations.
\end{abstract}

\section{Introduction}
\label{sec:introduction}

\begin{figure}[t]
\centering
\includegraphics[width=\linewidth]{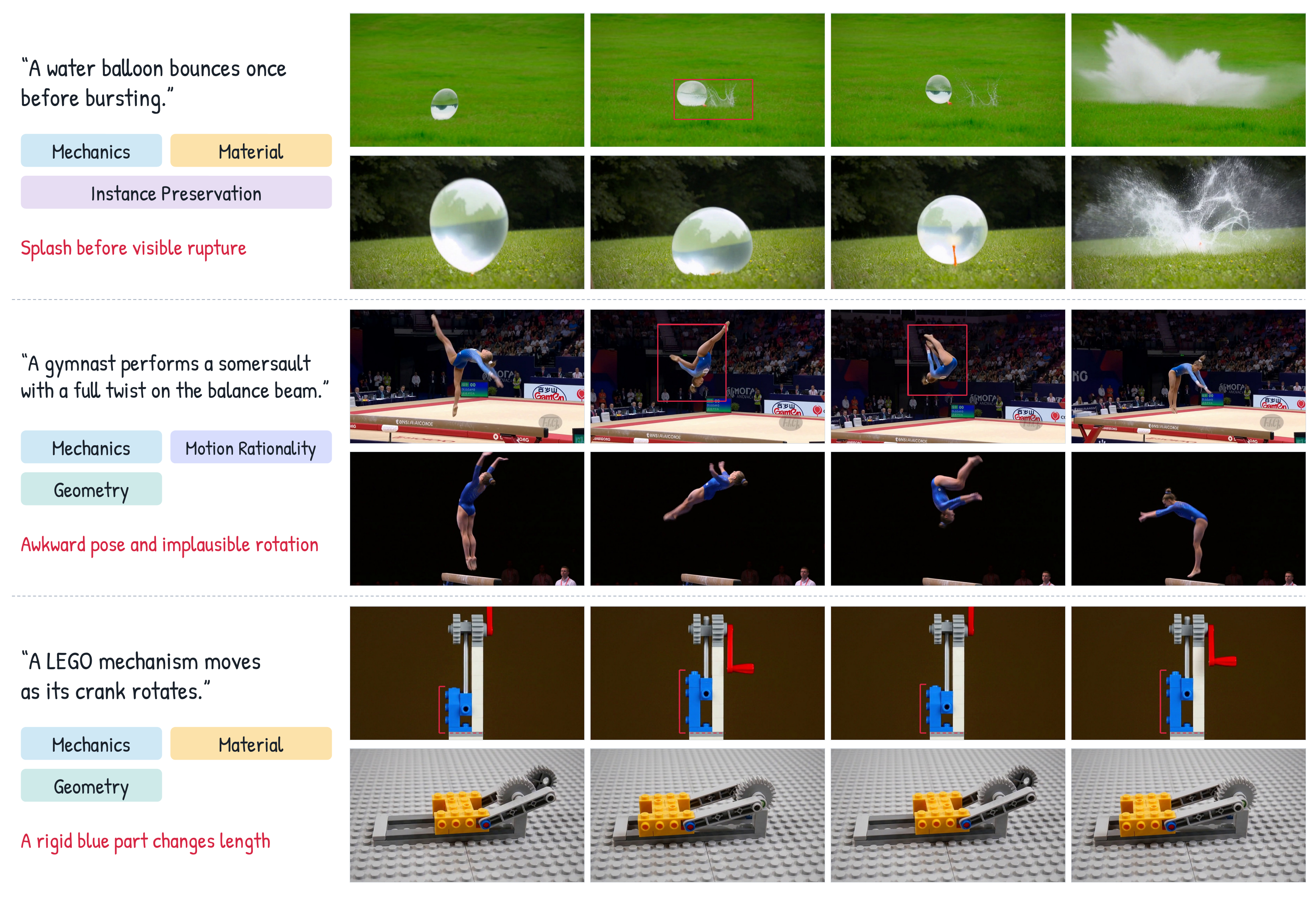}
\caption{Joint RL with the Phy-Judger reward corrects physical violations
  across multiple dimensions. For each prompt, the top row is generated
  before RL, with the violation written and marked in red; the bottom row
  is generated after joint RL, where the violation is corrected. Tags list
  the physical dimensions involved. More examples are shown in Figure~\ref{fig:more_examples}.}
\label{fig:teaser}
\end{figure}

Modern video diffusion and flow-matching generators~\citep{lumiere2024,cogvideox2024,wan2025} synthesize visually compelling clips, 
yet high visual fidelity does not guarantee physical plausibility. 
Generated videos frequently violate basic physical laws: 
a hand may penetrate a tabletop upon contact, 
oil and water may merge into a homogeneous liquid when poured together, 
or two walking pedestrians may fuse into one. 
Because standard denoising and flow-matching objectives optimize pixel- or latent-level reconstruction without explicitly penalizing physical failures, 
recent physics benchmarks—including VideoPhy-2~\citep{videophy2}, Physics-IQ~\citep{physicsiq}, Morpheus~\citep{morpheus}, PhyWorldBench~\citep{phyworldbench}, and PQSG-FinePhyEval~\citep{pqsg2026}—consistently expose severe deficits in physical commonsense. 
Addressing this gap requires physics-aware post-training and alignment~\citep{videoposttrain2026} driven by reliable physical reward signals (Figure~\ref{fig:teaser}).

Existing efforts toward physically plausible video generation follow three main paradigms, 
each facing critical limitations. 
First, conditioning-based methods inject physical representations—such as physical embeddings~\citep{physmaster}, state-transition tokens~\citep{phizero}, motion features~\citep{moalign}, or executable simulation programs~\citep{videococo}—into the generator, 
but lack closed-loop verification to penalize residual physical failures in rendered outputs. 
Second, offline preference optimization methods~\citep{phygdpo,rdpo,physcorr,videogpa} apply direct preference optimization on real clips or heuristic assessments, 
which often causes the generator to overfit superficial visual appearances of preferred videos rather than learning underlying physical dynamics. 
Third, online RL methods rely on hand-crafted, 
rule-based verifiers targeting isolated physical attributes, 
such as rigid-body mechanics~\citep{physrvg}, 
Newtonian dynamics~\citep{newtonrewards}, 
simulation-grounded 4D dynamics~\citep{phys4d}, 
or 3D geometric and camera consistency~\citep{worldr1,geoalign,camverse}. 
However, these single-attribute verifiers depend on brittle intermediate estimators (e.g., point tracks, 3D reconstructions, or simulation states) that frequently fail in open-world scenes, 
cannot be easily combined across heterogeneous physical domains without conflicting gradients, 
and leave out-of-scope violations completely unpenalized. 
While recent vision-language judges attempt broader evaluation via question graphs~\citep{pqsg2026}, 
world-model rewards~\citep{worldmodelbench2025}, 
or general video alignment~\citep{videoalign2025,rationalrewards2026,vajudger2026}, 
they lack spatiotemporally grounded physical violation supervision tailored for online RL.

We learn a reward that identifies when and where physical violations occur and use it to jointly train a prompt rewriter and a video generator.
We train our vision-language reward model,
\textbf{Phy-Judger}, on 10,114 curated preference pairs spanning 25 sub-scenes across five physical categories. 
Because subjective human judgments of physical plausibility vary widely across scenes, 
we fix preference labels deterministically by pair construction: 
half of the dataset pairs real clips with synthetic ones (\emph{real--synthetic}), 
while the other half pairs two synthetic videos of the same prompt (\emph{strong--weak} generators or \emph{original--perturbed} prompts). 
Including synthetic--synthetic comparisons aligns reward training with the distribution encountered during online RL rollouts and prevents the judge from exploiting real-vs.-synthetic appearance shortcuts. 
Annotators therefore do not subjectively decide which video is better; 
guided by human gold exemplars, 
they exclusively identify visible violations—annotated with physical dimensions, 
temporal intervals, and key-frame bounding boxes—that justify the construction label. 
Pairs lacking visible support are discarded, and retained rationales must pass an independent consistency checker that recovers the preference label from the text rationale alone.

Trained on this dataset, Phy-Judger generates spatiotemporally localized violation evidence prior to predicting preference labels and six dimension-wise physical scores. 
Furthermore, because user prompts are frequently underspecified—leaving the video generator to infer critical physical premises such as material properties, support structures, or contact mechanics—optimizing the video generator alone is insufficient. 
We formulate a joint online RL framework that co-optimizes a prompt policy and the video generator over shared rollout groups. 
By normalizing advantages independently across applicable physical dimensions before aggregation, 
our approach prevents high-variance dimensions from dominating optimization while enabling the prompt policy to explicitly specify missing physical conditions without altering core prompt semantics.

Our work makes three contributions.
(i) We curate 10,114 preference pairs across 25 sub-scenes in five categories, with construction-based labels and consistency-filtered rationales that locate violations in time and space.
(ii) We train \textbf{Phy-Judger} to ground its preferences and six physical scores in this evidence.
(iii) We use the resulting scores to update both policies on shared rollouts, normalizing advantages separately for each physical dimension.
This combines rationale-based rewards~\citep{rationalrewards2026}, prompt refinement~\citep{phyprompt}, joint policy optimization~\citep{promptrl}, and dimension-wise advantage estimation~\citep{vajudger2026} for physically plausible video generation.

Joint RL improves VBench-2.0 Physics by 3.03 percentage points on MiniMax-H3 and 4.38 points on Wan2.1-1.3B.
On MiniMax-H3, joint training outperforms video-only RL with dimension-wise advantages by 1.63 points on this metric.
The PhyWorldBench physical commonsense score rises from 0.155 to 0.203, and blinded human evaluations favor the jointly trained MiniMax-H3 by a 16.0-percentage-point win--loss margin.

\section{Related Work}
\label{sec:related_works}

\subsection{Physically Plausible Video Generation}
\label{sec:rel_physical}

Video generators are commonly trained with denoising or flow-matching
objectives~\citep{ddpm2020,lipman2023flow,liu2023rectified}, and physical
benchmarks show that they still violate physical
commonsense~\citep{vbench2,paibench,videophy2,phyworldbench,t2vphysbench}.
Prior methods follow three lines of work. The first injects
representations of physical dynamics into
generation~\citep{physmaster,phizero,physar,moalign,videococo}, but does
not check the generated video for physical failures. The second
post-trains generators with DPO on preferences built from real videos or
automated physical
assessments~\citep{phygdpo,rdpo,physcorr,videogpa,epipolardpo}, and may
inherit the appearance of the preferred videos. The third, closest to
ours, 
uses RL rewards from verifiers that each check one property, such
as rigid-body motion~\citep{physrvg}, Newtonian
dynamics~\citep{newtonrewards}, 4D dynamics~\citep{phys4d}, or 3D
structure and camera motion~\citep{worldr1,geoalign,camverse}. These
verifiers rely on measurements that are often unreliable in open-world
videos, and leave other violations unpenalized.
Among learned judges, PhyDetEx detects and explains physical violations
from real--generated pairs~\citep{phydetex}, while general video
rewards~\citep{videoalign2025,rationalrewards2026} are not tailored to
physics. 
We instead learn a single unified physical reward from preference pairs
that include generated--generated comparisons and rationales localizing
each violation, and use it for online RL.

\subsection{Online reinforcement learning and prompt refinement}
\label{sec:rel_rl}

Online policy optimization—spanning DDPO~\citep{ddpo}, DPOK~\citep{dpok}, Flow-GRPO~\citep{flowgrpo}, DanceGRPO~\citep{dancegrpo}, 
and DiffusionNFT~\citep{diffusionnft}—has become a primary mechanism for aligning visual generators with task-specific rewards~\citep{videoalign2025,worldr1} and dimension-wise advantage estimators~\citep{vajudger2026}. 
However, optimizing the video generator in isolation remains insufficient when user prompts omit critical physical premises such as material properties, 
contact mechanics, 
or support structures. 
While PhyPrompt~\citep{phyprompt} trains a standalone prompt refiner for a frozen generator, open-loop refinement cannot adapt to the evolving failure modes of an actively updated video policy. 
Conversely, PromptRL~\citep{promptrl} co-optimizes prompt and image policies for general aesthetics and semantic alignment, 
but lacks localized physical supervision and multi-dimensional credit assignment. 
We bridge this gap by using our learned physical reward to jointly optimize the video generator and prompt refinements that specify missing physical conditions while preserving the original entities, actions, and outcome.

\section{Preliminaries}
\label{sec:preliminaries}

Following DDPO~\citep{ddpo} and Flow-GRPO~\citep{flowgrpo}, the iterative
denoising process is formulated as a Markov decision process with state
$s_t \triangleq (c, t, x_t)$, action $a_t \triangleq x_{t-1}$, policy
$\pi_\theta(a_t \mid s_t) \triangleq p_\theta(x_{t-1} \mid x_t, c)$,
deterministic transitions, and a reward $r(x_0, c)$ given only at the
final step. Since the deterministic ODE sampler of flow matching models
provides neither exploration nor a tractable
$p_\theta(x_{t-1} \mid x_t, c)$, Flow-GRPO converts it into an equivalent
SDE that matches the marginal distribution at all timesteps. Its
Euler--Maruyama discretization defines an isotropic Gaussian policy
$\pi_\theta(x_{t-1} \mid x_t, c)$, where $t$ indexes denoising steps. 

Given a prompt $c$, the behavior policy $\pi_{\theta_{\mathrm{old}}}$ samples a group of $G$ rollouts $\{x^i_0\}_{i=1}^{G}$, and the group-relative advantage of the $i$-th sample is computed as
\begin{equation}
  \hat{A}^{\,i}
  = \frac{ r(x^i_0, c) - \mathrm{mean}\big( \{ r(x^j_0, c) \}_{j=1}^{G} \big) }
         { \mathrm{std}\big( \{ r(x^j_0, c) \}_{j=1}^{G} \big) } .
  \label{eq:grpo_adv}
\end{equation}
The policy $\pi_\theta$ is then updated by maximizing the clipped surrogate objective:
\begin{equation}
  \begin{split}
    \mathcal{J}_{\text{Flow-GRPO}}(\theta)
    = \mathbb{E}\Bigg[
      \frac{1}{G} \sum_{i=1}^{G} \frac{1}{T} \sum_{t=1}^{T}
      \Big(
        &\min\Big( \rho^{\,i}_t(\theta)\, \hat{A}^{\,i},\;
          \mathrm{clip}\big( \rho^{\,i}_t(\theta), 1-\varepsilon, 1+\varepsilon \big) \hat{A}^{\,i} \Big) \\
        &- \beta\, D_{\mathrm{KL}}\big( \pi_\theta(\cdot \mid s^i_t) \,\|\, \pi_{\mathrm{ref}}(\cdot \mid s^i_t) \big)
      \Big)
    \Bigg] ,
  \end{split}
  \label{eq:flowgrpo}
\end{equation}
where $\rho^{\,i}_t(\theta) = p_\theta( x^i_{t-1} \mid x^i_t, c ) / p_{\theta_{\mathrm{old}}}( x^i_{t-1} \mid x^i_t, c )$ is the per-step importance sampling ratio,
$\varepsilon$ is the clipping threshold, 
$\beta$ controls KL regularization strength,
and $\pi_{\mathrm{ref}}$ is the frozen reference policy.

\section{Method}
\label{sec:method}

\begin{figure}[t]
\centering
\includegraphics[width=\linewidth]{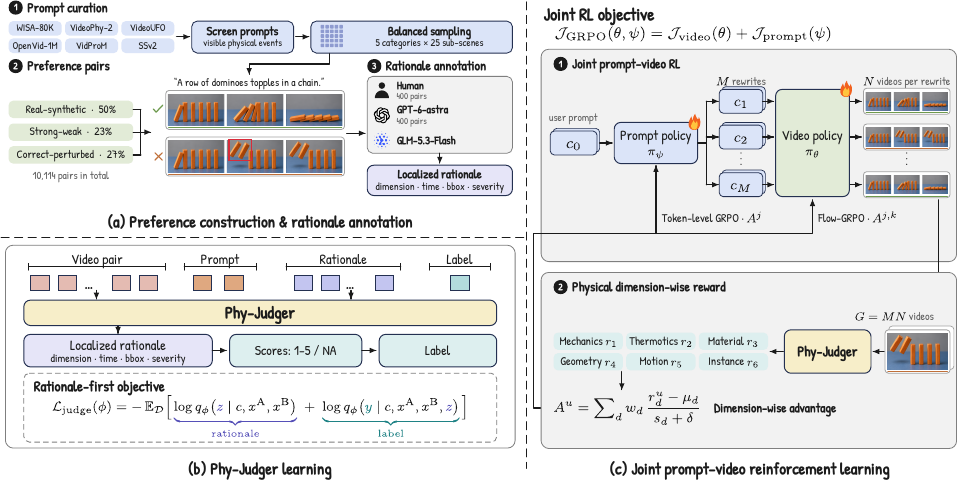}
\caption{Method overview. \textbf{(a)} We build physics preference pairs
  whose labels are fixed by construction and annotate them with localized
  rationales. \textbf{(b)} Phy-Judger, trained on these data, writes
  a rationale before predicting the label and scores each applicable physical
  dimension. \textbf{(c)} The prompt and video policies are jointly
  optimized on shared rollouts scored by Phy-Judger, using dimension-wise
  advantages.}
\label{fig:pipeline}
\end{figure}

Our framework improves the physical plausibility of a video generator
$\pi_\theta$ in three stages that follow the flow of supervision
(Figure~\ref{fig:pipeline}): we first construct a physics preference
dataset (Section~\ref{sec:dataset}), then train a VLM-based physical reward
model on it (Section~\ref{sec:reward}), and finally use this reward to
optimize the generator (Section~\ref{sec:physical_rl}). In the last stage,
a prompt policy $\pi_\psi$ is trained jointly with $\pi_\theta$ on the same
generated videos, rewriting user prompts to make physical conditions
explicit while preserving the requested content.

\subsection{Physics preference dataset}
\label{sec:dataset}

\paragraph{Data sources and pair construction.}
We screen six public datasets, WISA-80K~\citep{wisa},
VideoPhy-2~\citep{videophy2}, VideoUFO~\citep{videoufo},
OpenVid-1M~\citep{openvid}, VidProM~\citep{vidprom}, and
Something-Something~V2~\citep{ssv2}, for prompts that describe a visually
testable physical event, and group them into 25 sub-scenes under five
categories (human motion, indoor and everyday objects, industry and
robotics, traffic and vehicles, and nature and materials), 
which serve as the units for balanced
sampling (Appendix~\ref{app:prompt_pool}). These
corpora combine physics-curated prompts (WISA-80K, VideoPhy-2), prompts
written by real users (VidProM, VideoUFO), open-domain and everyday
 object scenes (OpenVid-1M, Something-Something~V2). 
 From these prompts, we construct preference pairs
$(c,x^{\mathrm A},x^{\mathrm B},y)$, in which both videos share the
prompt $c$ and the label
$y\in\{\mathrm A,\mathrm B\}$ marks the more physically plausible one.

We build three types of video pairs, in which the preferred label is known by construction: a real clip is preferred over a video generated from its caption (\emph{real--synthetic}), a stronger generator over a weaker one (\emph{strong--weak}, e.g., Wan3.0 or MiniMax-H3 over Wan2.1-1.3B), and a video generated from $c$ over one generated with the same seed from a perturbed prompt $\tilde c$ that adds a
single violation (\emph{correct--perturbed}). For
example, $\tilde c$ adds ``the chain suddenly stops halfway'' to
$c=$ ``a row of dominoes topples in a chain''. 
Real clips provide examples of physically correct motion, but a judge could separate them from generated videos by appearance alone.  The other two types avoid this problem 
because both videos are generated,
just like the videos the judge scores during RL.
 The detailed sources, filtering, and composition are summarized in
Appendix~\ref{app:preference_data}.

We annotate each pair with a rationale $z$ which includes, for each video,
per-dimension scores and the visible violations, each with its physical
dimension, time interval, key-frame bounding box, and severity. Specific 
annotation is tiered by cost: 
humans write 16 rationales per sub-scene (400 in
total), GPT-6-astra annotates another 400 pairs with few-shot human exemplars,
 and GLM-5.3-Flash annotates the rest with
exemplars from these 800; 
each annotator sees $c$, both videos, and $y$.
A construction label can be wrong, e.g., when both generated videos are equally plausible or equally implausible; the annotator then marks the pair \textsc{unsupported}, and it is discarded.
Because an annotator may misstate the evidence, a separate model checker
infers a label $\hat y$ from $z$ alone, and we retain
$\mathcal D=\{(c,x^{\mathrm A},x^{\mathrm B},z,y):\hat y=y\}$ among the
rationales that pass the schema, interval, and box checks. Rejected pairs
are replaced from the same sub-scene and pair type to keep the target
composition. In total, we retain 10,114 pairs: 50\% real--synthetic, 23\%
strong--weak, and 27\% correct--perturbed.

\subsection{VLM physical reward}
\label{sec:reward}

The 10k-scale preference dataset provides supervision for \emph{Phy-Judger}, the
VLM-based judge that scores generated videos during RL.  
We train Phy-Judger $q_\phi$ as a student model to generate the retained
rationale $z$ and the preference label $y$ for each pair video. 
Following the rationale-first supervision in
RationalRewards~\citep{rationalrewards2026}, we minimize
\begin{equation}
  \mathcal{L}_{\mathrm{judge}}(\phi)
  = - \mathbb{E}_{\mathcal{D}} \Big[
      \log q_\phi\big( z \mid c, x^{\mathrm{A}}, x^{\mathrm{B}} \big)
      + \log q_\phi\big( y \mid c, x^{\mathrm{A}}, x^{\mathrm{B}}, z \big)
    \Big] .
  \label{eq:judge}
\end{equation}
Training and testing share the same six-dimensional rubric and violation
schema; the pointwise and pairwise judge prompts, as well as the score
scale, are provided in Appendix~\ref{app:judge_prompts}.
At test time, given a single generated video $x$, Phy-Judger first
generates a rationale $z_x$ and then predicts an ordinal score for each
applicable dimension $d\in\mathcal A(x,c)$. 
 The pointwise
output serves as the physical reward for generator RL.

\subsection{Joint physical reinforcement learning}
\label{sec:physical_rl}

A user prompt $c_0$ often leaves physical premises such as material, contact, or support unspecified. We therefore jointly train a prompt policy $\pi_\psi$ that rewrites $c_0$ into prompts $c_j$ stating these premises, and the video policy $\pi_\theta$ that renders them. For each $c_0$, $\pi_\psi$ samples $M$ rewrites and $\pi_\theta$ generates $N$ videos
$\{x^{j,k}_0\}_{k=1}^{N}$ per rewrite $c_j$ ($j=1,\dots,M$), where $k$ indexes the videos sharing $c_j$, giving $G=MN$ videos. Instead of averaging dimension scores into a scalar reward, we keep the Phy-Judger score $r^{j,k}_d$ on each applicable physical dimension $d$.

Both policies use a dimension-wise advantage for a candidate $u$ with
scores $r^u_d$:
\begin{equation}
  A^{u}
  = \sum_{d} w_d\,
    \frac{r^{u}_d-\mu_d}{s_d+\delta} ,
  \label{eq:dimadv}
\end{equation}
where $\mu_d$ is the mean of $r_d$ over candidates with the same prompt as $u$, $s_d$ is the standard deviation over the whole batch as in the Flow-GRPO implementation, both over candidates to which $d$ applies, the term is zero if $d$ does not apply to $u$, and $\sum_d w_d=1$. Normalizing
before weighting keeps the most variable dimension from dominating. 
For $\pi_\theta$, $\mu_d$ averages over the $N$ videos generated from the same rewrite $c_j$.  For
$\pi_\psi$, $\mu_d$ averages over
the $M$ rewrites of the same prompt $c_0$.

The video policy maximizes the Flow-GRPO objective in \eqref{eq:flowgrpo}
with advantages $A^{j,k}$, denoted $\mathcal J_{\mathrm{video}}(\theta)$,
and the prompt policy maximizes its token-level GRPO counterpart with
advantages $A^{j}$, denoted $\mathcal J_{\mathrm{prompt}}(\psi)$, both on
the same rollout group:
\begin{equation}
  \mathcal J_{\mathrm{GRPO}}(\theta,\psi)
  = \mathcal J_{\mathrm{video}}(\theta) + \mathcal J_{\mathrm{prompt}}(\psi) .
  \label{eq:joint}
\end{equation}

\section{Experiments}
\label{sec:experiments}

\subsection{Experimental setup}

\paragraph{Models and optimization.}
We use MiniMax-H3 for the main experiments and evaluate joint RL on
Wan2.1-1.3B~\citep{wan2025} as a second video generator.
Phy-Judger is fine-tuned from Qwen3.5-9B for 10 epochs with LoRA rank 32,
$\alpha=64$, and the vision encoder frozen, using AdamW, a learning rate of
$2\times10^{-5}$ with cosine decay and 10\% warmup, and a batch size of 8.
We fine-tune the MiniMax-H3 video policy for 200 iterations with LoRA
rank 32, $\alpha=64$, AdamW, and a constant learning rate
of $3\times10^{-4}$.  The prompt policy uses Qwen3.5-4B with LoRA rank 16
and $\alpha=32$, a learning rate of $5\times10^{-6}$ decayed linearly to
zero, and a GRPO clipping range of 0.01. For joint RL, we use $M=4$ rewrites
per prompt and $N=4$ videos per rewrite, giving $G=MN=16$ videos per
group, and each batch contains 6 user prompts.  Training rollouts
use 20 denoising steps with 8 SDE steps, $384\times672$ resolution, and 124
frames. Phy-MiniMax-H3 denotes MiniMax-H3 after joint RL with Phy-Judger.

\paragraph{Reward and evaluation protocol.}
Phy-Judger provides the physical reward. HPSv3-general (HPS-G),
HPSv3-percentile (HPS-P), and the VideoAlign motion-quality (MQ) and
text-alignment (TA) scores serve as both auxiliary rewards and
general-quality metrics (Appendix~\ref{app:rl_reward}).
We use VBench-2.0 and PhyWorldBench for independent evaluation.
VBench-2.0~\citep{vbench2} scores five dimensions: Physics (VB-P),
Commonsense (VB-C), Human Fidelity, Controllability, and Creativity; each
dimension score is the mean of its sub-dimensions, and Total is the mean
of the five dimensions, following the official protocol.
PhyWorldBench~\citep{phyworldbench} reports semantic adherence (SA),
physical commonsense (PC), and their conjunction (Both).
We use Qwen3.8-27B as the PhyWorldBench evaluator for all models.

Phy-Judger variants are tested on a test set of 200 human-annotated
pairs that are not used in training or as few-shot annotation exemplars.
Preference accuracy (Acc., \%) is the accuracy of the chosen label, and
dimension MAE is the mean absolute error between predicted and human
dimension scores over applicable dimensions.
RL variants are tested on 200 prompts that are not used in RL training.
We score the videos with Phy-Judger for physics,
and with VideoAlign and HPSv3 for general quality.
Phy-Judger scores every video against the original prompt, also for
rows with prompt rewriting; because the RL rows optimize this score
directly, we also report VB-P and VB-C on the VBench-2.0 prompts as an
independent evaluator.

For human evaluation, annotators compare MiniMax-H3 before and after RL
on prompts sampled from the two benchmarks, using the same seed for
both videos of a pair. Videos are shown side by side in random order
without method names; annotators choose the more physically plausible
video or a tie. Each of 25 annotators
judges 15 pairs (375 judgments). Win, tie, and loss rates
are the fractions of pairs in which the video after RL is preferred, the
two are tied, or the video before RL is preferred.

\subsection{Ablation studies}
\label{sec:ablations}

We ablate the preference data annotation, training of Phy-Judger, and the
joint RL of the generator.

\paragraph{Preference data annotation.}
Table~\ref{tab:data_ablation} trains Phy-Judger on data built with
different annotation components. The table starts from zero-shot
annotation, in which GLM-5.3-Flash annotates every pair without
exemplars, must explain every construction label, and no rationale is
filtered. It then adds one component at a time: the few-shot exemplars;
the \textsc{unsupported} option, so that the annotator can reject a
construction label; and rationale consistency filtering. Every variant
uses 2,000 randomly sampled training pairs, and the zero-shot variant excludes the 200
human-annotated and 400 GPT-6-astra-annotated pairs.
All variants train Phy-Judger as in the last row of
Table~\ref{tab:judge_ablation}.
The few-shot exemplars add +8.5 preference accuracy and lower dimension
MAE from 1.42 to 0.46, because they show the annotator how humans score
each dimension. The \textsc{unsupported} option adds +3.0, as it removes
pairs whose label is wrong. Consistency filtering adds +1.5, since it
removes pairs whose rationale does not support the label.

\begin{table}[t]
\maintablespacing
\small
\begin{minipage}[b]{0.485\linewidth}
\centering
\caption{Preference-data ablation. Each component improves preference
  accuracy and dimension MAE. Best results in each column are bold.}
\label{tab:data_ablation}
\begin{tabular*}{\linewidth}{@{}l@{\extracolsep{\fill}}cc@{}}
\toprule
 & Acc. $\uparrow$ & MAE $\downarrow$ \\
\midrule
zero-shot annotation & 59.5 & 1.42\\
+ few-shot exemplars & 68.0& 0.46\\
+ \textsc{unsupported} & 71.0 & 0.43\\
+ consistency filtering (ours) & \textbf{72.5} & \textbf{0.42}\\
\bottomrule
\end{tabular*}
\end{minipage}\hfill
\begin{minipage}[b]{0.485\linewidth}
\centering
\caption{Phy-Judger ablation on the same data as Table~\ref{tab:data_ablation}.
  Each component improves both metrics. Best results in each column are bold.}
\label{tab:judge_ablation}
\begin{tabular*}{\linewidth}{@{}l@{\extracolsep{\fill}}cc@{}}
\toprule
 & Acc. $\uparrow$ & MAE $\downarrow$ \\
\midrule
pointwise, scores only & 62.5 & 0.60\\
+ rationale & 65.0 & 0.47\\
+ localization & 66.5 & 0.45\\
+ pairwise samples (ours) & \textbf{72.5} & \textbf{0.42}\\
\bottomrule
\end{tabular*}
\end{minipage}
\end{table}

\begin{table}[t]
\maintablespacing
\centering
\caption{Joint physical RL ablation on MiniMax-H3 with matched RL prompts
  and rollout budgets. All components improve physics; SFT reduces
  general quality. Best results in each column are bold.}
\label{tab:policy_ablation}
\small
\setlength{\tabcolsep}{3pt}
\begin{tabular*}{\linewidth}{@{}l@{\extracolsep{\fill}}ccccccc@{}}
\toprule
& \multicolumn{3}{c}{Physics} & \multicolumn{4}{c}{General quality} \\
\cmidrule(lr){2-4} \cmidrule(lr){5-8}
Method & Phy-Judger $\uparrow$ & VB-P $\uparrow$ & VB-C $\uparrow$ & MQ $\uparrow$ & TA $\uparrow$ & HPS-G $\uparrow$ & HPS-P $\uparrow$ \\
\midrule
MiniMax-H3 & 2.98 & 75.80 &  75.23 &1.57 & 2.14 & 2.94 & 6.76 \\
+ video-policy RL & 3.30 &  77.03& 76.55 & 1.65 & 2.18 & \textbf{3.30}  & 7.05\\
+ dimension-wise advantage & 3.44 & 77.20 & 76.92 & 1.66 & 2.16  & \textbf{3.30} & 7.05\\
+ prompt-policy RL (ours) & \textbf{3.62} & \textbf{78.83} & \textbf{78.04} & \textbf{1.81} & \textbf{2.73}  & 3.29 & \textbf{7.52}\\
\midrule
\multicolumn{8}{@{}l}{\textit{Alternatives}} \\
 prompt rewrite & 3.12 &76.40  &75.59 &1.61 & 2.20 & 3.02 &6.99 \\
 SFT on good videos& 3.34 & 77.23 &76.34  & 1.30 & 2.10 & 2.62 & 6.42\\
\bottomrule
\end{tabular*}
\end{table}

\paragraph{Phy-Judger learning.}
Table~\ref{tab:judge_ablation} keeps the training data fixed and changes
the supervision of Phy-Judger. Pointwise samples are obtained by splitting each
annotated pair into its two videos, each with its part of the rationale
and without the preference label. The table starts from training on
pointwise samples with dimension scores only, and adds one component at a
time: violations with their dimension, severity, and evidence; the time
interval and bounding box of each violation; and pairwise samples.
The rationale lowers dimension MAE from 0.60 to 0.47, because the judge
must name the violations behind each score. Localization adds +1.5
preference accuracy, as the judge must also point to when and where each
violation happens. Pairwise samples add +6.0 preference accuracy, since
the judge learns to compare two videos directly instead of scoring each
one alone.

\paragraph{RL with rewards.}
All variants in Table~\ref{tab:policy_ablation} use the same training
setting.
The table starts from the base model MiniMax-H3 and adds one component at a time:
video-policy RL with the averaged reward; the dimension-wise advantage in
\eqref{eq:dimadv}; and prompt rewriting with a trained prompt policy,
which gives joint RL. The prompt rewrite row keeps the prompt policy
untrained, which tests whether the gain of joint RL comes from training
the prompt policy or from prompt expansion itself. The SFT row replaces
online RL with supervised fine-tuning on preferred videos.

\begin{figure}[t]
\centering
\includegraphics[width=\linewidth]{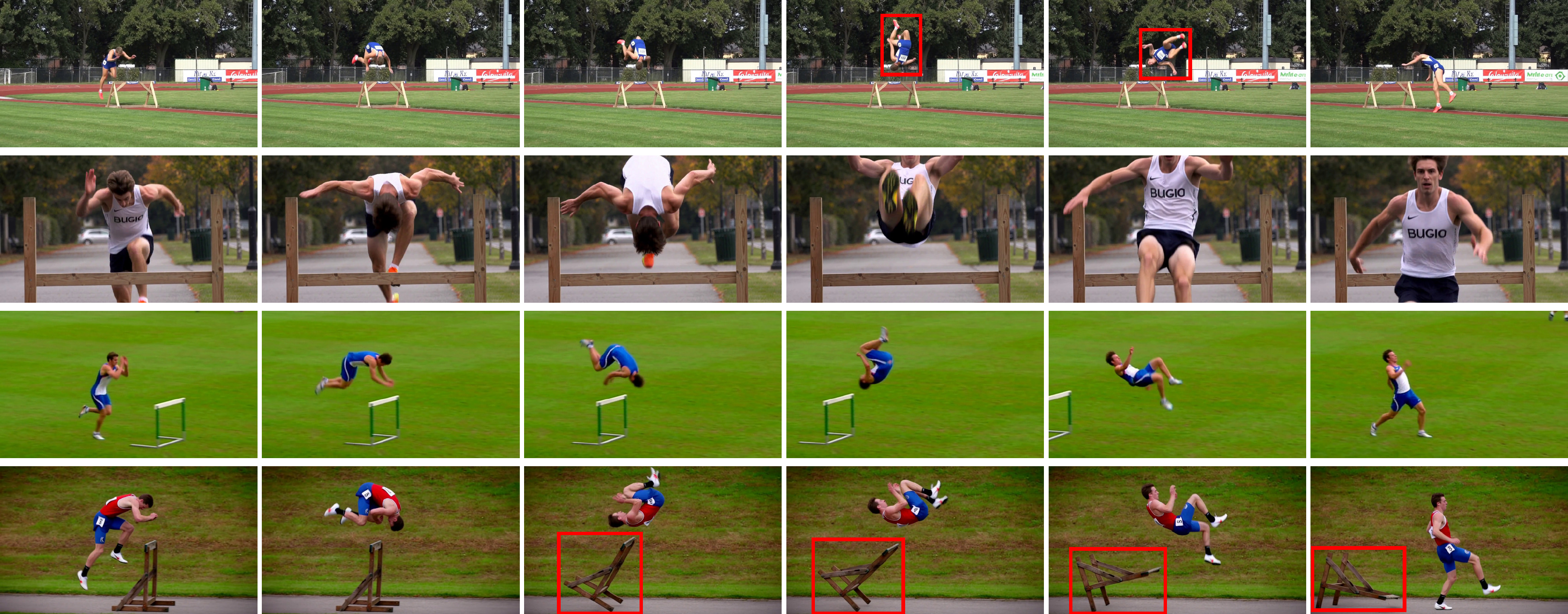}
\caption{Rows from top
  to bottom: base model, joint RL, SFT on good videos, and prompt rewrite.
  The base model changes pose
  abruptly in mid-air, SFT lowers visual quality, and with prompt rewrite
  the hurdle still falls over with no force on it.}
\label{fig:ablation_vis}
\end{figure}

\begin{figure}[t]
\centering
\includegraphics[width=\linewidth]{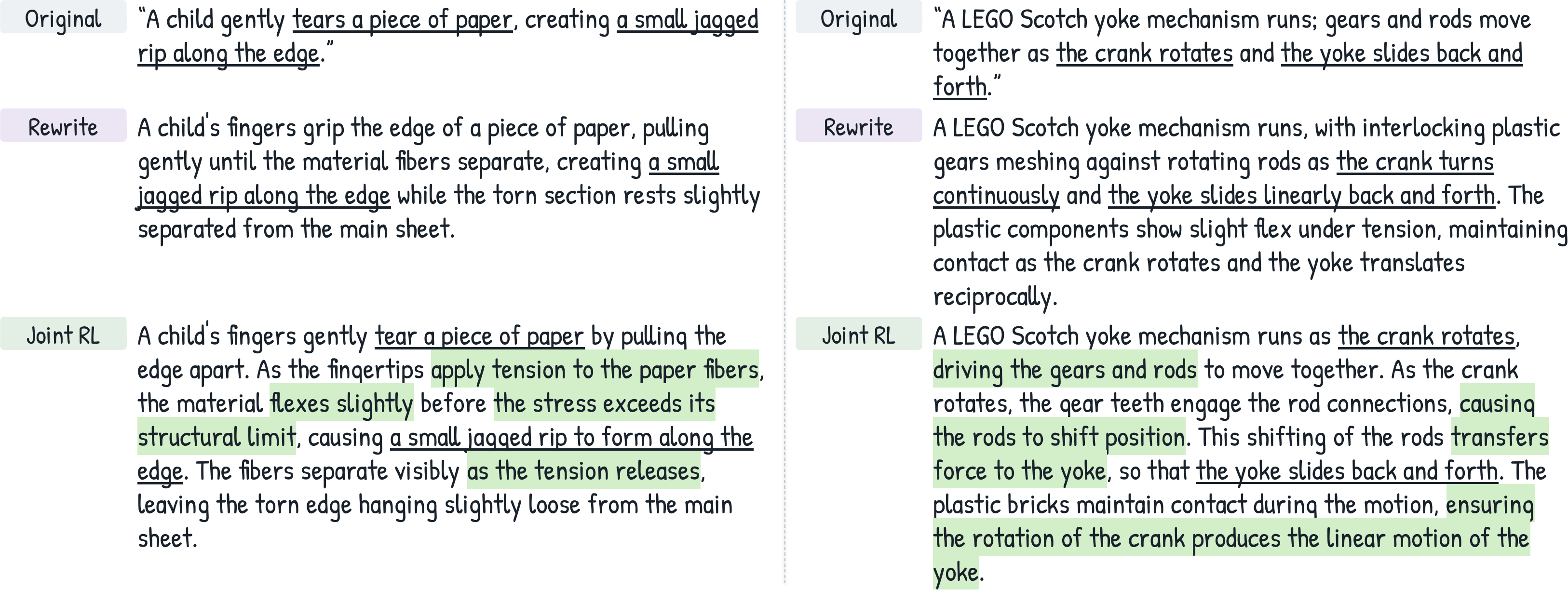}
\caption{Different prompts strategies. Rewrite is from the untrained
  prompt policy. The trained prompt policy (Joint RL) keeps the requested
  event (underlined) and adds the physical conditions that cause it, such
  as tension, stress, or force transfer (highlighted), which Rewrite does
  not state. }
\label{fig:prompt_rewrite}
\end{figure}

Each component raises both the Phy-Judger and the VBench-2.0 scores
(Table~\ref{tab:policy_ablation}).
Video-policy RL adds +0.32 Phy-Judger, since the generator learns directly
from Phy-Judger rewards on its own videos. The dimension-wise advantage
adds +0.14, because a high score in one dimension no longer hides a
violation in another. Prompt-policy RL adds +1.63 VB-P and +0.57 text
alignment, as the trained prompt policy spells out the physical
conditions that the generator would otherwise miss
(Figure~\ref{fig:prompt_rewrite}). The prompt rewrite
row gains only +0.06 text alignment: an untrained prompt policy only makes
the prompt longer and does not learn which details matter. SFT gains about
as much as video-policy RL on physics but lowers MQ by 0.27, because it
copies the look of the preferred videos, including real clips
(Figure~\ref{fig:ablation_vis}).

\subsection{Main results}
\label{sec:exp_generation}

\paragraph{VBench-2.0 across generators.}
Joint RL improves both physical metrics on two video generators.
On MiniMax-H3, Physics rises by 3.03 percentage points and Commonsense
by 2.81, with changes of at most 1.6 points on the remaining dimensions
(Table~\ref{tab:vbench_main}). On Wan2.1-1.3B, Physics rises from
59.76\% to 64.14\% and Commonsense from 64.25\% to 69.76\%, gains of
4.38 and 5.51 percentage points, respectively. Table~\ref{tab:wan_rl}
in Appendix~\ref{app:wan} reports all seven metrics for Wan2.1-1.3B.

\begin{figure}[t]
\centering
\includegraphics[width=\linewidth]{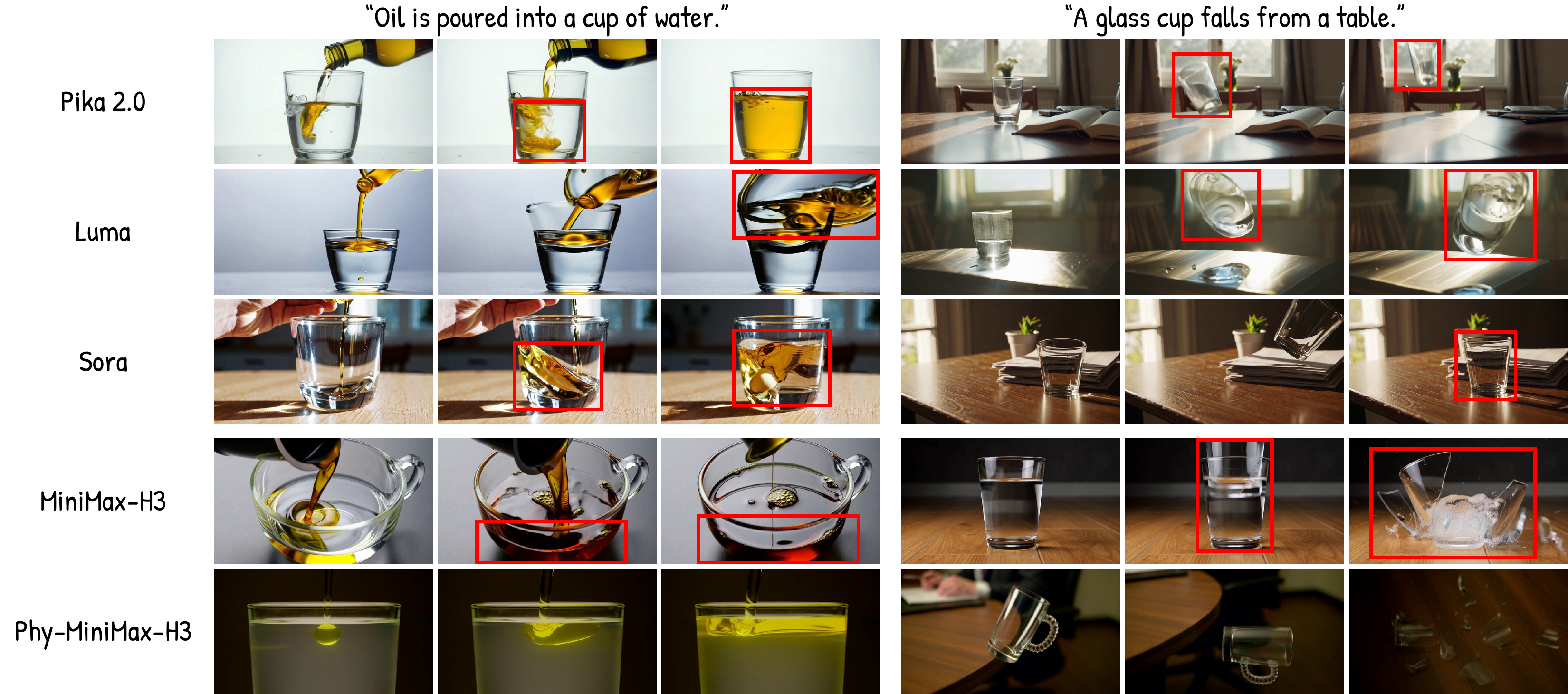}
\caption{Qualitative comparison on two  prompts of PhyWorldBench, three frames
  each. In the other rows, the oil mixes with or sinks in the water, and
  the cup floats in the air or breaks on the table. Phy-MiniMax-H3 keeps
  the oil on top of the water, and the cup falls off the table before it
  breaks. Red boxes mark the violations.}
\label{fig:qualitative}
\end{figure}

\paragraph{PhyWorldBench on MiniMax-H3.}
Joint RL raises overall PC by 0.048 and Both by 0.043, with gains on
both Fundamental and Composite Physics (Table~\ref{tab:phyworld_main}).
SA also rises by 0.041 when evaluated against the original prompt.
Figure~\ref{fig:qualitative} shows two examples.

\begin{table}[!t]
\maintablespacing
\centering
\caption{VBench-2.0 results (\%). Joint RL raises Physics and Commonsense
  by 3.03 and 2.81 points, respectively, and Total from 65.67 to 67.17
  over MiniMax-H3; other dimensions remain stable or improve.
  Best results in each column are bold.}
\label{tab:vbench_main}
\small
\setlength{\tabcolsep}{3pt}
\begin{tabular*}{\linewidth}{@{}l@{\extracolsep{\fill}}cccccc@{}}
\toprule
Model & Physics $\uparrow$ & Commonsense $\uparrow$ & Human Fidelity $\uparrow$ & Controllability $\uparrow$ & Creativity $\uparrow$ & Total $\uparrow$ \\
\midrule
HunyuanVideo & 60.20 & 63.44 & 82.41 & 28.60 & 41.84 & 55.30 \\
CogVideoX-1.5 & 63.23 & 58.18 & 72.14 & 29.57 & 43.66 & 53.35 \\
Sora & 57.19 & 64.31 & 87.72 & 22.09 & \textbf{60.56} & 58.38 \\
Kling 1.6 & 64.35 & 65.45 & 83.56 & 33.05 & 48.58 & 59.00 \\
\midrule
MiniMax-H3 & 75.80 & 75.23 & 90.13 & 39.33 & 47.84 & 65.67 \\
Phy-MiniMax-H3 & \textbf{78.83} & \textbf{78.04} & \textbf{91.72} & \textbf{39.50} & 47.76 & \textbf{67.17} \\
\bottomrule
\end{tabular*}
\end{table}

\begin{table}[t]
\maintablespacing
\centering
\caption{PhyWorldBench results. Joint RL raises overall PC/Both by
  0.048/0.043 over MiniMax-H3. Best results in each column are bold.}
\label{tab:phyworld_main}
\footnotesize
\setlength{\tabcolsep}{2.5pt}
\begin{tabular*}{\linewidth}{@{}l@{\extracolsep{\fill}}cccccccccccc@{}}
\toprule
\multirow{2}{*}{Model} & \multicolumn{3}{c}{Fundamental Physics} & \multicolumn{3}{c}{Composite Physics} & \multicolumn{3}{c}{Anti-Physics} & \multicolumn{3}{c}{Overall} \\
\cmidrule(lr){2-4} \cmidrule(lr){5-7} \cmidrule(lr){8-10} \cmidrule(lr){11-13}
& SA $\uparrow$ & PC $\uparrow$ & Both $\uparrow$ & SA $\uparrow$ & PC $\uparrow$ & Both $\uparrow$ & SA $\uparrow$ & PC $\uparrow$ & Both $\uparrow$ & SA $\uparrow$ & PC $\uparrow$ & Both $\uparrow$ \\
\midrule
Pika 2.0 & \textbf{0.603} & 0.167 & 0.149 & 0.400 & 0.102 & 0.095 & 0.171 & \textbf{0.029} & \textbf{0.029} & 0.499 & 0.133 & 0.121 \\
Luma & 0.444 & 0.135 & 0.106 & 0.305 & 0.098 & 0.086 & 0.095 & 0.000 & 0.000 & 0.368 & 0.111 & 0.090 \\
Sora & 0.454 & 0.137 & 0.102 & 0.295 & 0.083 & 0.067 & 0.057 & 0.019 & 0.010 & 0.367 & 0.109 & 0.082 \\
Kling-1.6 & 0.432 & 0.111 & 0.086 & 0.273 & 0.060 & 0.057 & 0.086 & 0.010 & 0.010 & 0.350 & 0.086 & 0.070 \\
CogVideoX-1.5 & 0.392 & 0.137 & 0.106 & 0.257 & 0.057 & 0.041 & 0.038 & 0.000 & 0.000 & 0.316 & 0.099 & 0.076 \\
Hunyuan & 0.397 & 0.133 & 0.094 & 0.292 & 0.086 & 0.060 & 0.057 & 0.010 & 0.010 & 0.331 & 0.107 & 0.075 \\
\midrule
MiniMax-H3 & 0.564 & 0.187 & 0.165 & 0.413 & 0.133 & 0.121 & 0.162 & \textbf{0.029} & \textbf{0.029} & 0.478 & 0.155 & 0.138 \\
Phy-MiniMax-H3 & \textbf{0.603} & \textbf{0.235} & \textbf{0.206} & \textbf{0.460} & \textbf{0.197} & \textbf{0.181} & \textbf{0.190} & \textbf{0.029} & \textbf{0.029} & \textbf{0.519} & \textbf{0.203} & \textbf{0.181} \\
\bottomrule
\end{tabular*}

\vskip\floatsep
\centering
\caption{Human evaluation against MiniMax-H3 (\%). Phy-MiniMax-H3 is preferred
  more often than the base model, with a 16.0-point win--loss margin.}
\label{tab:human_eval}
\small
\begin{tabular*}{\linewidth}{@{}l@{\extracolsep{\fill}}ccc@{}}
\toprule
& \multicolumn{3}{c}{Physical plausibility} \\
\cmidrule(lr){2-4}
 & Win & Tie & Loss \\
\midrule
Phy-MiniMax-H3 vs.\ MiniMax-H3 & 49.1 & 17.9 & 33.1 \\
\bottomrule
\end{tabular*}
\end{table}

\paragraph{Human evaluation.}
In Table~\ref{tab:human_eval}, annotators prefer the video after joint RL
in 49.1\% of comparisons and the base model in 33.1\%, with 17.9\% ties.
This gives a 16.0-percentage-point win--loss margin and an approximately
59.7\% win rate among non-tied judgments. The 375 judgments from 25
annotators use matched-seed pairs, randomized presentation order, and
hidden method names, providing an assessment independent of the
automatic evaluators. This human preference trend agrees with the gains
on VBench-2.0 and PhyWorldBench, supporting improvements in visible
physical plausibility beyond the learned reward score.

\FloatBarrier
\section{Conclusion}
\label{sec:conclusion}

We train Phy-Judger on 10,114 preference pairs with rationales that
identify when and where physical violations occur. Its scores guide
joint training of a prompt policy that specifies missing physical
conditions and a video generator that renders the event.
Joint RL improves VBench-2.0 Physics and Commonsense by 3.03 and 2.81
percentage points on MiniMax-H3 and by 4.38 and 5.51 points on
Wan2.1-1.3B, respectively. On MiniMax-H3, the PhyWorldBench physical
commonsense score rises from 0.155 to 0.203, and human evaluators
prefer the jointly trained model more often than the base model.

\clearpage
\section*{AI use statement}

In this work, we used generative AI video tools to generate synthetic data and
to clean and reformat data as part of our method: LLMs screen and rewrite
prompts, video generators produce the synthetic videos, and VLMs write
most rationales (Section~\ref{sec:dataset}). We have not used generative
AI tools for other tasks with required disclosure. Additionally, we used
generative AI tools to draft and edit parts of the paper, create figures,
and edit code. We have reviewed all AI-assisted work. We take
responsibility for the final content of this work, including text,
claims or artifacts produced with the aid of generative AI.

\section*{Reproducibility statement}

Sections~\ref{sec:method} and~\ref{sec:experiments} describe the method
and training settings, and Appendix~\ref{app:phy_reward_data} gives the
data construction, prompts, and reward details. We will release the code,
checkpoints, and datasets.

\bibliography{iclr2027_conference}
\bibliographystyle{iclr2027_conference}

\clearpage

\appendix
\raggedbottom 
\newcommand{\appendixtablespacing}{%
  \setlength{\belowcaptionskip}{6pt}%
  \renewcommand{\arraystretch}{1.12}%
}
\section{Preference Data, Phy-Judger, and RL Details}
\label{app:phy_reward_data}

This section describes the preference data, the training and prompts of
Phy-Judger, and the prompts and rewards used in RL.

\subsection{Prompt Pool and Scene Taxonomy}
\label{app:prompt_pool}

\paragraph{Sources and screening.}
We pool the text of six public corpora: WISA-80K~\citep{wisa}, the
VideoPhy-2 training split~\citep{videophy2}, VideoUFO~\citep{videoufo},
OpenVid-1M~\citep{openvid}, VidProM~\citep{vidprom}, and
Something-Something~V2~\citep{ssv2}. After
normalization this gives about 146k unique prompts. A text-only LLM
screener (Qwen3.8-27B) judges every prompt independently for four
physical phenomena: coupled physical interaction, complex human motion,
geometric consistency under articulation or viewpoint change, and instance
preservation through occlusion. For each phenomenon it returns
\emph{yes}, \emph{no}, or \emph{uncertain}, a difficulty level, and
verbatim evidence quotes from the prompt. Prompts that describe animation,
CGI, gameplay, montage, stop-motion, or time-lapse are excluded. A second,
blind call re-checks each positive phenomenon using only that phenomenon's
criterion. The screener uses only explicit prompt evidence; it does not
rewrite prompts or add events. Near-duplicates are removed by retrieving
TF-IDF nearest neighbours and asking the LLM whether two prompts describe
the same concrete action process; prompts that differ in action sequence,
contact, support, or occlusion are kept.

\paragraph{Scene taxonomy and balanced sampling.}
Each retained prompt is assigned to one of the 25 sub-scenes in
Table~\ref{tab:scene_taxonomy}; prompts that fit no sub-scene are
discarded. We then sample prompts so that categories, sub-scenes, and
physical phenomena are as balanced as the candidates allow. After that we have 23k prompts. Real--synthetic
pairs require a real clip, so their prompts come from the corpora that
provide videos (WISA-80K, VideoUFO, and Something-Something~V2); the two
synthetic--synthetic pair types may use prompts from any corpus.

\begin{table}[ht]
\appendixtablespacing
\centering
\caption{Scene taxonomy of the preference corpus. Each category has five
sub-scenes.}
\label{tab:scene_taxonomy}
\small
\begin{tabular}{@{}p{0.22\linewidth}p{0.72\linewidth}@{}}
\toprule
Category & Sub-scenes \\
\midrule
Human motion & jumping; flips and gymnastics; running and stopping;
  dance and balance; ball sports \\
Indoor and everyday objects & dropping and bouncing; stacking and
  toppling; pouring and splashing; cutting and tearing; rolling and
  sliding \\
Industry and robotics & conveyor transfer; grasping and placing;
  machining and pressing; gears and linkages; lifting and hoisting \\
Traffic and vehicles & braking; turning; collisions; wheel--road contact;
  cyclists and pedestrians \\
Nature and materials & fluid flow; melting and freezing; combustion;
  animal locomotion; wind, snow, and sand \\
\bottomrule
\end{tabular}
\end{table}

\subsection{Video Pair Construction}
\label{app:preference_data}

\paragraph{Pair types.}
The retained corpus has three pair types, and in each the construction
rule fixes which video is preferred. Real--synthetic pairs (50\%) pair a
real clip with a video generated from its realized caption; the real clip
is preferred. Strong--weak generator pairs (23\%) take two videos for the
same prompt from a stronger and a weaker generator, matched in duration and
resolution; the stronger generator's video is preferred.
Correct--perturbed prompt pairs (27\%) use the same generator and seed to
render the prompt $c$ and a perturbed prompt $\tilde c$ that adds one
localized physical violation; the video from $c$ is preferred. A judge could separate real--synthetic pairs by source cues rather than physical
quality. Two measures limit this shortcut: the other half of the corpus
compares synthetic videos only, and every real--synthetic pair must be supported by a visible violation in the
synthetic video; if the teacher finds none, it returns
\textsc{unsupported} and the pair is removed.

Generators are assigned to a strong or a weak tier before annotation using
their published physical-commonsense scores on VideoPhy-2 and PAI-Bench;
each strong--weak pair takes one generator from each tier.
All videos are re-encoded with the same codec, frame rate, resolution,
metadata policy, and duration range; real clips are trimmed and cropped to
the generators' duration range and aspect ratio. Watermarks and source
identifiers are removed before annotation and training. Teachers and
annotators receive only the original prompt $c$; the pair type and the
perturbed prompt $\tilde c$ are withheld. The preferred video is assigned
to position A or B uniformly at random, so A and B each account for half
of the labels.

\paragraph{Perturbed prompts.}
For correct--perturbed pairs, an LLM rewrites $c$ into $\tilde c$ by
adding one visible violation tied to an action or relation already present
in the scene. The dimension and error type come from the fixed set in
Table~\ref{tab:error_types}, and the rewrite follows the prompt below.

\begin{table}[ht]
\appendixtablespacing
\centering
\caption{Error types used to build perturbed prompts.}
\label{tab:error_types}
\small
\begin{tabular}{@{}p{0.22\linewidth}p{0.72\linewidth}@{}}
\toprule
Dimension & Error types \\
\midrule
Mechanics & contact without response; unsupported gravity or support;
  friction or inertia violation; action at a distance; momentum-transfer
  violation; buoyancy or density violation; deformation violation;
  support--motion mismatch \\
Thermotics & spontaneous phase change; non-conserving phase change;
  reversed thermal direction \\
Material behavior & rigidity violation; unsupported fracture; solubility or
  mixing violation; fluid or particle anomaly \\
Geometry & non-conserving scale change; depth-order violation; shape or
  topology corruption; multi-view inconsistency \\
Motion rationality & perturbed trajectory; speed discontinuity; suppressed
  action consequence; temporal-progression violation; pose--motion
  mismatch; rolling-motion mismatch \\
Instance preservation & instance appearance; instance disappearance;
  instance merge or split; material non-conservation \\
\bottomrule
\end{tabular}
\end{table}

\begin{promptbox}{Physics-Error Prompt Perturbation}
\small
\textbf{Input:} A text-to-video prompt $c$ and the allowed error types.

\textbf{Task:} Identify who or what acts, what is acted on, and which contact,
support, motion, or state change the prompt describes. Rewrite $c$ so that
exactly one of these existing relations fails in a clearly visible way,
using one allowed error type.

\textbf{Constraints:} Keep all entities, the setting, the main activity, the
camera, and the style. Add one primary violation only. Do not add entities,
tools, forces, heat sources, cuts, or effects to motivate it. Describe
visible evidence that rules out the most relevant ordinary explanation. Do
not treat foreshortening, flexible deformation, fluid inertia, ordinary
deceleration, or brief occlusion as a violation.

\textbf{Output format:} JSON with keys \texttt{perturbed\_prompt},
\texttt{dimension}, \texttt{error\_type}, \texttt{target}, and
\texttt{added\_text}.
\end{promptbox}

\subsection{Tiered Rationale Annotation}
\label{app:annotation}

\paragraph{Rationale schema.}
A rationale records, for each video, the per-dimension scores and every
visible violation. A violation has a dimension, start and end timestamps,
a key-frame timestamp inside that interval, a bounding box
$[x_1,y_1,x_2,y_2]$ on the key frame in coordinates normalized to
$[0,1000]$, and one
sentence of visible evidence. The box covers the entity whose behavior is
implausible at the key frame. The same schema is used by human annotators,
the model teachers, and Phy-Judger.

\paragraph{Human gold rationales.}
For each of the 25 sub-scenes, annotators write 16 gold rationales. Annotators see the prompt, both videos at their native
frame rate, and the construction label. They mark every violation in the
schema above and may reject the label as \textsc{unsupported}. The 400 gold
rationales define what counts as a violation and how severe it is within
each sub-scene.

\paragraph{GPT-6-astra tier.}
GPT-6-astra annotates 400 further pairs, 16 per sub-scene with the same
pair-type mix. For each target pair, it receives the prompt, both
time-indexed videos, the construction label, and 16 human exemplars from
the same sub-scene and pair type. Exemplars are given as text (prompt,
label, and gold rationale); only the target pair is given as video.

\paragraph{GLM-5.3-Flash tier.}
GLM-5.3-Flash annotates the remaining pairs with the same prompt.
Its 32 exemplars are drawn from the 800 human and GPT-6-astra rationales of
the same sub-scene and pair type.

\paragraph{Preference-anchored rationale prompt.}
GPT-6-astra and GLM-5.3-Flash use the same prompt, following the
preference-anchored strategy of RationalRewards~\citep{rationalrewards2026}.
For each pair we sample up to four teacher rationales.
\begin{promptbox}{Preference-Anchored Rationale Generation}
\small
\textbf{Input:} \texttt{TEXT}, \texttt{VIDEO\_A}, \texttt{VIDEO\_B}, the
construction label \texttt{Y}, and \texttt{EXEMPLARS}: gold rationales
from the same sub-scene and pair type, given as text.

\textbf{Task:} Produce the Phy-Judger JSON response that explains
\texttt{Y} using only visible evidence in \texttt{VIDEO\_A} and
\texttt{VIDEO\_B}. Follow the exemplars' standard for what counts as a
violation and how severe it is, but do not copy their content. Localize
every claimed violation with timestamps and a key-frame bounding box, and
make all dimension-score orderings consistent with \texttt{Y}.

\textbf{Preference anchor:} \texttt{Y} is fixed by how the pair was built. Do
not change it.

\textbf{Output format:} Return the structured Phy-Judger JSON response. Be
concise and avoid generic praise. If no visible violation or difference in
the videos supports \texttt{Y}, output exactly \texttt{UNSUPPORTED}.
\end{promptbox}

\paragraph{Unsupported pairs.}
\label{app:unsupported}
A construction label can be wrong, e.g., when both generated videos are
equally plausible or equally implausible, or when the synthetic video of
a real--synthetic pair shows no visible violation. Such a pair is marked
\textsc{unsupported} and removed.

\paragraph{Consistency filtering.}
\label{app:consistency}
A rationale is kept only if it passes the schema, interval, and box checks,
has no score--decision contradiction, and a checker that sees neither the
videos nor the label recovers the construction label from it. A pair whose
rationales are all rejected is removed.

Of the 23k pairs from balanced sampling, 54\% are \textsc{unsupported} and
5\% fail consistency filtering. GLM-5.3-Flash finally gives 9,314
valid pairs, and we retain 10,114 pairs in total.

\subsection{Phy-Judger Training}
\label{app:judge_model}

GPT-6-astra and GLM-5.3-Flash serve as offline teachers during data
construction. We deploy the Qwen3.5-9B student locally for RL.
We train Phy-Judger on pairs and on individual videos. To form pointwise
samples, we split each pair, keep each video's rationale, and omit the
preference label.
Phy-Judger is tested on 200 human-annotated pairs that are not used in
training or as few-shot annotation exemplars. All pairs sharing the same
prompt, video, real source clip, near-duplicate clip, or perturbed prompt
are assigned to the same split to prevent data leakage.

Each 5--10 second video is sampled uniformly into 20--40 ordered frames.
Every frame carries its original frame index and timestamp. To localize
violations in time and space, the sampler may additionally supply up to eight dense frames
around candidate anomaly peaks; total input is capped at 48 frames per
video. Training, validation, reward inference, and all ablations use the
same sampling rule.

\subsection{Phy-Judger Prompts and Output Scale}
\label{app:judge_prompts}

\paragraph{Score scale.}
For each applicable dimension, the judge assigns an integer from 1 to 5:
\begin{itemize}
  \item 5: fully plausible; no observable violation;
  \item 4: plausible overall, with only a minor or ambiguous local deviation;
  \item 3: a noticeable moderate deviation or an incomplete physical outcome;
  \item 2: a major violation that materially changes the event; and
  \item 1: a critical, impossible, or event-dominating violation.
\end{itemize}

The pointwise and pairwise prompts differ only in the input, the
decision, and the output keys, so we show them in one box.

\begin{promptbox}{Pointwise and Pairwise Judgment}
\small
\textbf{Role:} You are Phy-Judger, an evaluator of physical plausibility in
generated video.

\textbf{Input:} A text condition and one time-indexed video (pointwise), or
two time-indexed videos, A and B (pairwise).

\textbf{Task:} First verify that the described event is observable in every
video. Judge only visible evidence under ordinary real-world conditions,
unless the text specifies a different environment or an intentionally
anti-physical event. Do not reward cinematic style, beauty, or sharpness,
except when poor visibility prevents judgment.

\textbf{Dimensions:} \emph{mechanics; thermotics; material behavior; geometry;
motion rationality; instance preservation.} Evaluate only applicable
dimensions.

\textbf{Scoring:} For every violation, report its dimension, start and end
timestamps, a key-frame timestamp inside that interval, a bounding box
$[x_1,y_1,x_2,y_2]$ on the key frame normalized to $[0,1000]$ around the
implausible entity, and a
brief description of visible evidence. Score each applicable dimension from 1 to 5; use
\texttt{NA} when it cannot be observed or does not apply. A serious violation
must not be offset by unrelated appearance quality.

\textbf{Decision (pairwise only):} Output exactly one of \texttt{A},
\texttt{B}, or \texttt{INVALID}. Choose the video that is more physically
plausible; use \texttt{INVALID} only when the described event is not
observable.

\textbf{Output format:} Return valid JSON only. Pointwise: keys
\texttt{mode} (\texttt{POINTWISE}), \texttt{event\_present},
\texttt{video}, and \texttt{confidence}. Pairwise: keys \texttt{mode}
(\texttt{PAIRWISE}), \texttt{event\_present}, \texttt{video\_a},
\texttt{video\_b}, \texttt{comparison}, and \texttt{confidence}; the
\texttt{comparison} object contains the decision and concise comparative
evidence. Each video object must contain \texttt{dimension\_scores},
\texttt{violations}, \texttt{overall\_score}, and
\texttt{concise\_evidence}. If the event is not observable, set
\texttt{event\_present} to \texttt{false} and \texttt{overall\_score} to
\texttt{INVALID}.
\end{promptbox}

\subsection{Prompt Collection for Joint Physical RL}
\label{app:rl_prompts}

We collect a prompt set of 2,000 unique prompts after scene balanced sampling. The prompt set is
constructed independently of Phy-Judger to avoid a circular definition in
which the judge supplies its own training or RL conditions.
RL prompts follow the scene taxonomy in Table~\ref{tab:scene_taxonomy},
with 400 prompts per category spread evenly over its five sub-scenes. Each
category is further crossed with the six physics dimensions. All prompts
pass the constrained prompt realization in Section~\ref{app:prompt_pool}.

\subsection{RL Reward Weights}
\label{app:rl_reward}

We convert Phy-Judger's predictions to rewards in $[0,1]$. For both
policies, \eqref{eq:dimadv} assigns weight $0.7/6$ to each physical
dimension and $0.3/4$ to each auxiliary reward (HPS-G, HPS-P, MQ, TA).
We keep these weights fixed when replacing Phy-Judger with untuned
Qwen3.5-9B in Appendix~\ref{app:qwen_rl}.

\clearpage
\section{More Qualitative Results}
\label{app:more_examples}

\begin{figure}[h]
\centering
\includegraphics[width=\linewidth]{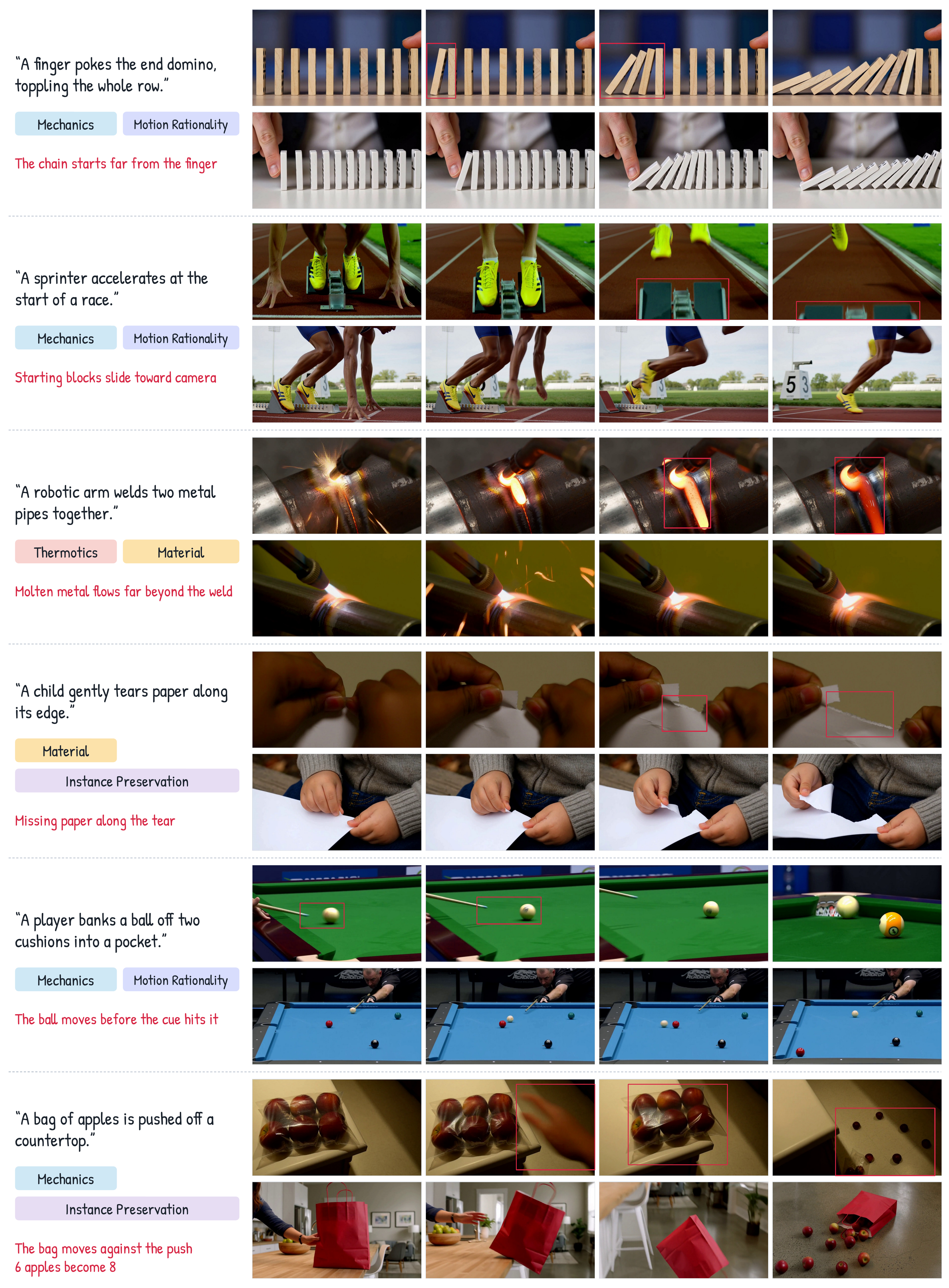}
\caption{More examples of joint RL with the Phy-Judger reward. For each prompt,
  the top row is generated before RL, with the violation written and marked
  in red; the bottom row is generated after joint RL, where the violation is
  corrected. Tags list the physical dimensions involved.}
\label{fig:more_examples}
\end{figure}

Figure~\ref{fig:more_examples} shows six more prompts in the same format as
Figure~\ref{fig:teaser}.

\clearpage
\section{Joint Reinforcement Learning on Wan2.1-1.3B}
\label{app:wan}

We apply joint RL with Phy-Judger to Wan2.1-1.3B~\citep{wan2025}
to test whether the improvements observed on MiniMax-H3 extend to
a second generator. We compare the base model with the jointly trained
prompt policy and video generator (Phy-Wan2.1-1.3B) using the seven
metrics in Table~\ref{tab:policy_ablation}.

\begin{table}[ht]
\appendixtablespacing
\centering
\caption{Wan2.1-1.3B before and after joint RL. VB-P and VB-C are
  VBench-2.0 Physics and Commonsense scores (\%). The last row gives
  the absolute change in each metric, in percentage points for VB-P
  and VB-C. Higher values are better for all metrics.}
\label{tab:wan_rl}
\small
\setlength{\tabcolsep}{3pt}
\begin{tabular*}{\linewidth}{@{}l@{\extracolsep{\fill}}ccccccc@{}}
\toprule
& \multicolumn{3}{c}{Physics} & \multicolumn{4}{c}{General quality} \\
\cmidrule(lr){2-4} \cmidrule(lr){5-8}
Model & Phy-Judger & VB-P & VB-C & MQ & TA & HPS-G & HPS-P \\
\midrule
Wan2.1-1.3B & 2.34 & 59.76 & 64.25 & 0.81 & 1.95 & 2.57 & 6.02 \\
Phy-Wan2.1-1.3B & \textbf{3.17} & \textbf{64.14} & \textbf{69.76} &
  \textbf{1.20} & \textbf{2.41} & \textbf{2.89} & \textbf{6.66} \\
\midrule
Change & $+0.83$ & $+4.38$ & $+5.51$ & $+0.39$ & $+0.46$ & $+0.32$ & $+0.64$ \\
\bottomrule
\end{tabular*}
\end{table}

The Phy-Judger score rises from 2.34 to 3.17, and all four general-quality
scores increase (Table~\ref{tab:wan_rl}). These five metrics contribute to
the training reward. VBench-2.0 provides an independent check on the
physical gains. Physics improves by 4.38 percentage points and
Commonsense by 5.51 points.

\section{Comparisons with Untuned Qwen3.5-9B and PhyPrompt}
\label{app:additional_baselines}

\subsection{Physical judgment before and after fine-tuning}
\label{app:qwen_judge}

We evaluate Qwen3.5-9B and its fine-tuned counterpart, Phy-Judger, with
the same rubric on the 200 held-out video pairs from
Tables~\ref{tab:data_ablation} and~\ref{tab:judge_ablation}.
Human annotators judge the two videos in random order without seeing
their sources or construction labels. Three experts mark the time
interval and bounding box of each violation before seeing model outputs.
For each model-reported violation that the experts confirm is visible,
we measure temporal and box intersection over union (tIoU and box IoU)
against their annotations and average over the three experts.

\begin{table}[ht]
\appendixtablespacing
\centering
\caption{Preference accuracy (Acc., \%) and violation localization.
  Invalid JSON counts as an incorrect preference and zero overlap.
  The rightmost columns evaluate both judges on the same 155 pairs
  for which untuned Qwen3.5-9B returned valid JSON.}
\label{tab:qwen_judge}
\small
\setlength{\tabcolsep}{3pt}
\begin{tabular*}{\linewidth}{@{}l@{\extracolsep{\fill}}ccccccc@{}}
\toprule
& Valid JSON & \multicolumn{3}{c}{All 200 pairs} & \multicolumn{3}{c}{Matched 155 pairs} \\
\cmidrule(lr){3-5}\cmidrule(lr){6-8}
Judge & (\%) & Acc. & tIoU & Box IoU & Acc. & tIoU & Box IoU \\
\midrule
Untuned Qwen3.5-9B & 77.5 & 43.5 & 0.23 & 0.20 & 56.1 & 0.30 & 0.26 \\
Phy-Judger & \textbf{100.0} & \textbf{72.5} & \textbf{0.48} & \textbf{0.44} &
  \textbf{73.5} & \textbf{0.49} & \textbf{0.44} \\
\bottomrule
\end{tabular*}
\end{table}

On the matched subset, fine-tuning improves preference accuracy by
17.4 percentage points and increases both temporal and spatial overlap
(Table~\ref{tab:qwen_judge}). For reference, pairwise agreement among
the three experts averages 0.67 tIoU and 0.62 box IoU on the full set.

Across all 200 pairs, we also measure the fraction of reported violations
that experts confirm (precision) and the fraction of expert-marked
violations that the model detects (recall). Invalid outputs receive zero
for both metrics. Fine-tuning raises precision from 55.0\% to 71.5\% and
recall from 28.5\% to 68.5\%. Untuned Qwen3.5-9B reports 1.5 violations
per pair on average, Phy-Judger reports 2.4, and the experts mark 2.3.

\clearpage
\subsection{Untuned Qwen3.5-9B as the physical reward}
\label{app:qwen_rl}

To isolate the effect of fine-tuning the reward model, we train the prompt
policy and MiniMax-H3 jointly with either untuned Qwen3.5-9B or Phy-Judger
as the physical judge. Both runs use the same rubric, frame sampling,
rollout budget, and auxiliary rewards (Appendix~\ref{app:rl_reward}).
We score videos from both runs with Phy-Judger
and use VBench-2.0 Physics (VB-P) and Commonsense (VB-C) as independent
measures of physical plausibility.

\begin{table}[ht]
\appendixtablespacing
\centering
\caption{Effect of the physical reward on MiniMax-H3. The first column
  identifies the reward used during training. The Phy-Judger column
  reports evaluation scores for all three models. VB-P and VB-C are
  percentages. Higher values are better.}
\label{tab:qwen_rl}
\small
\setlength{\tabcolsep}{3pt}
\begin{tabular*}{\linewidth}{@{}l@{\extracolsep{\fill}}ccccccc@{}}
\toprule
& \multicolumn{3}{c}{Physics} & \multicolumn{4}{c}{General quality} \\
\cmidrule(lr){2-4}\cmidrule(lr){5-8}
Physical reward & Phy-Judger & VB-P & VB-C & MQ & TA & HPS-G & HPS-P \\
\midrule
None (base model) & 2.98 & 75.80 & 75.23 & 1.57 & 2.14 & 2.94 & 6.76 \\
Untuned Qwen3.5-9B & 3.00 & 75.92 & 75.40 & 1.78 & 2.67 & \textbf{3.30} & 7.32 \\
Phy-Judger & \textbf{3.62} & \textbf{78.83} & \textbf{78.04} &
  \textbf{1.81} & \textbf{2.73} & 3.29 & \textbf{7.52} \\
\bottomrule
\end{tabular*}
\end{table}

With untuned Qwen3.5-9B, joint RL improves VB-P by 0.12 percentage
points and VB-C by 0.17 points over the base model
(Table~\ref{tab:qwen_rl}). Replacing this reward with Phy-Judger adds
2.91 points on VB-P and 2.64 on VB-C. The two runs have nearly
identical HPS-G scores (3.30 and 3.29).

\subsection{Prompt refinement with a frozen generator}
\label{app:phyprompt}

We freeze MiniMax-H3 and compare two prompt rewriters, the untrained
policy from Table~\ref{tab:policy_ablation} and the RL-trained
PhyPrompt~\citep{phyprompt}. We also evaluate generator-only RL with
dimension-wise advantages and joint RL. Phy-Judger scores each video
against the original user prompt.

\begin{table}[ht]
\appendixtablespacing
\centering
\caption{Prompt rewriting and generator training on MiniMax-H3.
  A dash denotes generation from the original prompt without rewriting.
  VB-P and VB-C are VBench-2.0 scores (\%).}
\label{tab:phyprompt}
\small
\setlength{\tabcolsep}{3pt}
\begin{tabular*}{\linewidth}{@{}l@{\extracolsep{\fill}}llccc@{}}
\toprule
Method & Rewriter & Generator & Phy-Judger & VB-P & VB-C \\
\midrule
MiniMax-H3 & -- & Frozen & 2.98 & 75.80 & 75.23 \\
Untrained rewriter & Untrained & Frozen & 3.12 & 76.40 & 75.59 \\
PhyPrompt & Trained & Frozen & 3.38 & 77.15 & 76.73 \\
Generator-only RL & -- & Trained & 3.44 & 77.20 & 76.92 \\
Joint RL (ours) & Trained & Trained & \textbf{3.62} & \textbf{78.83} & \textbf{78.04} \\
\bottomrule
\end{tabular*}
\end{table}

With the generator frozen, PhyPrompt raises VB-P from 76.40\% to
77.15\% and VB-C from 75.59\% to 76.73\% over the untrained rewriter
(Table~\ref{tab:phyprompt}). Its scores are within 0.2 percentage
points of generator-only RL on both metrics. Joint RL improves VB-P
and VB-C by 1.68 and 1.31 points over PhyPrompt and by 1.63 and 1.12
points over generator-only RL, respectively.

\section{Limitations}
\label{app:limitations}

We evaluate joint RL on MiniMax-H3 and Wan2.1-1.3B. Only MiniMax-H3
undergoes both PhyWorldBench and human evaluation before and after RL.
The results may change with other generators, longer training runs,
longer videos, or higher resolution. We have not measured how
Phy-Judger's accuracy scales with the number of preference pairs
or human rationales.
Phy-Judger writes a rationale before each score, so a reward call is
slower than that of a scalar reward model, which makes larger RL runs
more costly.

\end{document}